\documentclass{article}
\usepackage{spconf,amsmath,amssymb,graphicx}
\usepackage{enumitem}
\setlist{nosep, leftmargin=14pt}
\usepackage{booktabs}
\usepackage{array}
\usepackage{stfloats}
\usepackage{url}
\usepackage[table]{xcolor}
\definecolor{gain}{RGB}{214,239,214}
\definecolor{loss}{RGB}{246,214,214}
\makeatletter\let\inputrows\@@input\makeatother 
\makeatletter\renewcommand\section{\@startsection{section}{1}{\z@}{2ex plus .5ex minus .2ex}{1ex plus .2ex}{\normalfont}}\makeatother

\title{Where is the nodule? Refinement of nodule localisation in generated CT reports at inference time}

\name{F. Cremonesi$^1$, G. Orlando$^1$, O. Humbert$^{2,3}$, M. Lorenzi$^1$}
\address{$^1$ EPIONE, Centre Inria de l'Université Côte d'Azur, Sophia Antipolis, France \\
$^2$ Dep. of Nuclear Medicine, Centre Antoine Lacassagne, Nice, France \\
$^3$ Université Côte d’Azur, CNRS, Inserm, iBV, Nice, France}

\begin{document}
\maketitle

\begin{abstract}
	Vision-Language Models (VLMs) generating reports for 3D CT rarely localise lung nodules correctly beyond laterality, yet accurate and detailed localisation in radiology reports guides surgical planning, follow-up, and biopsy.
	We propose to evaluate localisation directly in free-text reports, and publish a new benchmark based on CT-RATE and a comprehensive set of localisation metrics.
	Across five VLMs, lobe and segment localisations stay at or below .21 and .04 F1.
    We study inference-time refinement to correct generated reports without modifying the VLM. 
	Self-refinement without external evidence gave no improvement, while correction with segmentation-derived evidence improved localisation at finer anatomical detail; however, false positives limit nodule detection below the strongest VLM.
	We propose Calibrated Gate, a Bayesian rule that weighs, claim by claim, segmenter agreement against the VLM's statements, calibrated by simple counting from contingency tables using labelled patients.
	Gated refinement retains the lobe and segment gains of segmentation-based refinement (+.25 and +.15 F1 on average) while preserving the strongest VLM's nodule detection.
\end{abstract}


\section{Introduction}
\label{sec:intro}

Accurate localisation of nodular lesions in radiology reports of computed tomography (CT) scans is paramount to ensure proper surgical planning, determine follow-up recommendations, and identify viable biopsy options~\cite{kikano2015nodule}.
Yet, report-generating Vision Language Models (VLMs) rarely localise their claims beyond laterality~\cite{wang2026dcppd,monon2026lost}.
Here, we study the evaluation and correction of spatial localisation of lung nodules in VLM-generated reports.
Existing benchmarks evaluate localisation using information outside of the report: grounding datasets score single sentences against masks or boxes~\cite{baharoon2026rexgroundingct}, spatial question answering benchmarks query models explicitly~\cite{monon2026lost}, while LLM-as-judge only give coarse location scores~\cite{zhu2025gptradscore}.
None measures whether VLMs place nodule findings at the correct lobe or segment location, nor penalises stating locations for nodules that do not exist.
Beyond measuring these errors, report refinement techniques can be used to correct existing claims without retraining the generator from scratch.
Methods that fine-tune the generator with anatomy-grounding~\cite{wang2026dcppd}, or train correctors~\cite{asiimwe2024medautocorrect} have been proposed, but they all require training of deep models, predicated on large datasets, independent validation cohorts, and computational infrastructure. 
To address scalability and data availability, past research has focused on approaches that correct generated reports at inference time. 
For example, one can reprompt the VLM to refine its own report~\cite{madaan2023selfrefine}, but the VLM rarely adds new information it did not previously have.
Alternatively, one can leverage external evidence, e.g. from segmentations~\cite{yin2024woodpecker,li2025vep}.
For lung nodules, segmentation models can be unreliable and prone to false positives~\cite{setio2017validation}, while a strong VLM may detect nodules more precisely, calling for a method that adaptively weighs the two sources.
To achieve inference-time improvement of lung nodule localisation claims in CT reports, we propose:
1) a report-grounded localisation benchmark and evaluation framework\footnote{Available at \url{https://gitlab.inria.fr/fcremone/claim-localisation-ct-reports}}; 
2) a comprehensive analysis of five state-of-the-art VLMs and four refinement approaches;
3) Calibrated Gate: an adaptive fusion of the VLM baseline report with localisation evidence from segmentation expert models.

\begin{figure*}[t]
\centering
\includegraphics[width=0.8\textwidth]{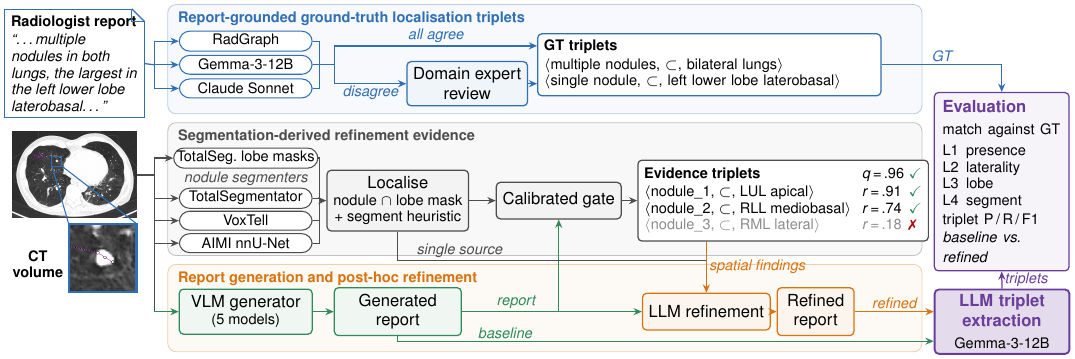}
\caption{Top: Contribution: lung nodule localisation benchmark with report-based GT. Middle: segmentation evidence is obtained from three segmenters' nodule masks, and localised with lobe segmentations plus geometric heuristics for bronchopulmonary segments. Contribution: the Calibrated Gate selects which claims to inject, weighing VLM and segmenter claims. Bottom and right: Report generation and refinement. Contribution: localisation triplet extraction and evaluation framework. 
}
\label{fig:method}
\end{figure*}

\section{Methods}
\label{sec:eval}
\label{sec:method}


\textbf{Report-grounded ground-truth benchmark.} 
We build a ground-truth (GT) dataset providing structured, report-derived localisation labels based on the CT-RATE validation split (1564 images, 1304 subjects)~\cite{hamamci2026ctrate}.
Nodule locations are represented as \texttt{subject, relation, object} triplets, where the subject encodes the nodule multiplicity, the relation is fixed to \texttt{contained\_in}, and the object encodes laterality, lobe, and segment (see Table~\ref{tab:metric_example}).
To obtain these, we extract localisation claims from the CT-RATE reports using three automatic extractors: RadGraph~\cite{jain2021radgraph}, Gemma-3-12B-Instruct~\cite{gemmateam2025gemma3}, and Claude Sonnet~\cite{anthropic2025claude}.
We confirm the triplets of reports where all three extractors agree on both subject and object, while a domain expert reviews all others, as shown in the top blue row of Fig.~\ref{fig:method}.
We obtain a GT dataset of 1016 triplets linked to 1564 reports, of which 658 (42.1\%) mention at least one nodule.
Of these nodule-positive reports, 241 (36.6\%) stated only the generic \texttt{bilateral} localisation, 36 (5.5\%) mentioned only a specific laterality, 96 (14.6\%) localised up to lobe level, and 284 (43.2\%) localised up to segment level.

\textbf{Evaluation metrics for report-based localisation claims.} 
We introduce hierarchical and triplet-level metrics, denoted by L and T respectively, in Table~\ref{tab:metric_example}.
L1 indicates binary presence of at least one nodule in the whole report.
Conditional metrics L2 (laterality), L3 (lobe) and L4 (segment) compare per-report location sets projected to the target level, scoring only reports whose GT has a mention at that level.
Negative metrics L2n, L3n, and L4n also include nodule-negative reports, scoring any claim on those reports as a false positive.
It therefore holds that Ln $\leq$ L, with equality when the VLM does not hallucinate locations at that level on nodule-free reports.
The triplet-based T metric requires strict subject and object matching in a report, while T$^\mathrm{H}$ allows a predicted single subject to match a GT multiple, and a more-specific object prediction to match the corresponding coarser GT.
All results are micro F1 and confidence intervals (CI) are bootstrapped at patient level, with $\alpha=.05$.
We note that using the report as the GT has the important consequence of counting real, but unreported, nodules as false positives.

\begin{table}[htb]
\centering
\scriptsize
\caption{Example scoring VLM reports against GT. P1/P2: patient 1 and 2; RUL / LLL / RML: right upper / left lower / right middle lobe. $\subset$ = \texttt{contained\_in}.}
\label{tab:metric_example}
\setlength{\tabcolsep}{2pt}
\begin{tabular}{@{}l>{\raggedright\arraybackslash}p{5.1cm}cc@{}}
\toprule
Patient, Report & \multicolumn{3}{l}{Triplets} \\
\midrule
P1, GT & \multicolumn{3}{l}{\texttt{single} $\subset$ RUL anterior; \texttt{multiple} $\subset$ left lung} \\
P1, VLM & \multicolumn{3}{l}{\texttt{single} $\subset$ RUL; \texttt{single} $\subset$ LLL} \\
P2, GT & \multicolumn{3}{l}{no nodule} \\
P2, VLM & \multicolumn{3}{l}{\texttt{single} $\subset$ RML} \\
\midrule
Metric & What is compared (GT vs. VLM) & TP/FP/FN & F1 \\
\midrule
L1 presence & P1 TP; P2 FP & 1/1/0 & .67 \\
L2 laterality & P1 \{R, L\} vs.\ \{R, L\} & 2/0/0 & 1.00 \\
L2n laterality & + P2: $\emptyset$ vs. \ \{R\}& 2/1/0 & .80 \\
L3 lobe & P1 \{RUL\} vs.\ \{RUL, LLL\}; left lung dropped & 1/1/0 & .67 \\
L3n lobe & + P2: $\emptyset$ vs. \{RML\} & 1/2/0 & .50 \\
L4 segment & P1 \{RUL anterior\} vs.\ $\emptyset$  & 0/0/1 & .00 \\
L4n segment & P2 not added: no segment in VLM report& 0/0/1 & .00 \\
\midrule
T strict & no identical triplet & 0/3/2 & .00 \\
T$^\mathrm{H}$ hierarchical & P1: LLL $\Leftrightarrow$ left lung: TP. RUL $\nLeftrightarrow$ RUL anterior (coarser): FP + FN. P2:  FP & 1/2/1 & .40 \\
\bottomrule
\end{tabular}
\end{table}




\textbf{VLM report evaluation.}
We prompted five generators to produce a baseline CT report: CT-CHAT~\cite{hamamci2026ctrate}, MedScribe~\cite{orlando2026medscribe}, KerVL-3B~\cite{bumgardner2026kervljepa}, BTB3D~\cite{hamamci2025btb3d}, and NV-Reason-CT~\cite{myronenko2026nvreasonct}.
For each report, we automatically extract triplets using Gemma and score them with the metrics introduced above (see Fig.~\ref{fig:method}, bottom orange and right purple boxes).
We selected Gemma, because it matched or beat Sonnet on L1–L3 (L1 .96/.93, L3 .82/.81) and trailed on L4 (.64/.74), while RadGraph collapses below laterality (L3 .14). 

\textbf{Report refinement.}
Among inference-time approaches, we consider evidence-free and evidence-based methodologies. 
We adapt two versions of the evidence-free Self-Refine paradigm~\cite{madaan2023selfrefine}: the same VLM prompted for critique based on the report and image, and a report-only LLM version.
For evidence-based approaches, we adapt Woodpecker~\cite{yin2024woodpecker}, which extracts localisation claims from the report, verifies them against expert-model evidence (here, the segmentation triplets), and rewrites only the unsupported claims.
We also consider VEP~\cite{li2025vep}, which injects the evidence into the VLM prompt, as well as a simple LLM Rewrite approach, prompting the LLM to update the report by considering the evidence as gold standard.

\textbf{Segmentation-based evidence.}
We consider three lung nodule segmentation models, TotalSegmentator~\cite{wasserthal2023totalsegmentator}, AIMI nnU-Net~\cite{murugesan2024aimi}, and VoxTell~\cite{rokuss2026voxtell}; while for lung lobe masks we only use TotalSegmentator (see Fig.~\ref{fig:method}, grey middle lane).
We identify individual nodules through connected component (CC) analysis, and assign laterality and lobes according to maximum overlap between the CC and the lobe mask.
Lacking segment-level masks, we partition each lobe using heuristics defined in the lobe's coordinate system, using volume percentiles (e.g. the \texttt{apical} segment occupies the superior third of the lobe) or, for basal segments, partitioning into equal angles from the region's centroid.
Each segmented nodule leads to one evidence triplet qualified up to the segment level.
In addition to single-segmenter sources, we explore different consensus strategies: mask fusion with STAPLE~\cite{warfield2004simultaneous}, union of all triplets, and Majority Vote (MV).

\textbf{Calibrated Gate: Adaptive fusion of VLM and segmentation evidence.}
We propose the Calibrated Gate for weighing claims from the VLM baseline report against the segmentation-based evidence.
We apply an empirical Bayes approach where the prior is built from the segmentation evidence and the likelihood from the unrefined VLM report.
We consider the claim $G_{L}$ that the GT report states a nodule at location $L$, with $\mathcal{E}$ the segmentation and VLM evidence.
We factorize the probability that such a claim is correct into two components, i) a report-level presence term $q$,  and ii) a claim-specific location term $r$:
\begin{equation}
    P(G_{L} \mid \mathcal{E}) = 
    \underbrace{P(G \mid \mathcal{E})}_{\text{presence}\,q}
    \underbrace{P(G_{L} \mid G, \mathcal{E})}_{\text{location}\,r},
\end{equation}
where $G$ signifies that at least one nodule is stated in the GT report.
We model the evidence differently for the two terms after applying Bayes' formula.
We match segmented nodules by centroid, and denote as $k_{n,L}$ the number of segmenters that localised nodule $n$ at location $L$.
For presence, we assume that the only informative evidence comes from $K = \max_{n,L} k_{n,L}$, and from $V$, whether the VLM-generated report mentions at least one nodule:
\begin{equation}\label{eq:bayes_q}
                q = \frac{P(V \mid G, K)\,P(G \mid K)}{P(V \mid K)}.
\end{equation}
For location, we assume that the informative evidence comes from $K_L = \max_{n} k_{n,L}$, and from $V_L$, which measures whether the VLM agrees with this claim, contradicts it, or does not report anything at this anatomical level:
\begin{equation}\label{eq:bayes_r}
                r = \frac{P(V_L \mid G_{L}, G, K_L)\,P(G_{L} \mid G, K_L)}{P(V_L \mid G, K_L)}.
\end{equation}

In practice, we estimate the right hand side of~\eqref{eq:bayes_q} and~\eqref{eq:bayes_r} non-parametrically, as smoothed frequencies of the corresponding cell in contingency tables counted from ground-truth annotations, without assuming any functional form.
The gating decision is then taken by comparing the presence posterior to a threshold $q \geq \tau^{\text{pres}}$ at the report level, and then conditionally checking per-level thresholds $r \geq \tau^{\text{L}}$ for each claim.
To avoid label leakage in the evaluation, we split the dataset in 5 patient-level folds (1040 calibration patients), and thresholds are set at half the ungated F1~\cite{lipton2014optimal} in each fold.
The gate has a few dozen free parameters per VLM, which are all fitted in a few seconds on a CPU, without gradient-based training.
For comparison, we implement conformal edit, an adaptation of the conformal risk control paradigm~\cite{angelopoulos2024conformal} applied to the gate's out-of-fold posteriors, using the per-report loss from~\cite{mohri2024language}, and a target risk level $\alpha = .4$.

\section{Results}
\label{sec:results}

\textbf{Evaluation of unrefined VLMs.}
We first assess VLMs' ability to output correct and detailed lung nodule localisations in reports at baseline, without refinement.
Table~\ref{tab:baseline} shows a decreasing trend in the hierarchical metrics across all VLMs, as the anatomical level gets more specific, with an average L2n .45, L3n .08, L4n .02.
For detecting nodules, the L1 F1 was .52 on average across VLM, with the best L1 result of .72 by NV-Reason-CT.

\begin{table}[t]
\centering
\footnotesize
\caption{Evaluation of baseline reports without refinement, micro F1. Bold: best generator.}
\label{tab:baseline}
\setlength{\tabcolsep}{2.2pt}
\begin{tabular}{@{}lccccccccc@{}}
\toprule
Generator & L1 & L2 & L2n & L3 & L3n & L4 & L4n & T & T$^\mathrm{H}$ \\
\midrule
\inputrows tables/table_2_v6_table_baseline_rows_noci.tex
\bottomrule
\end{tabular}
\end{table}

\textbf{Evaluation of report refinement.} 
We assess different refinement paradigms and report their performance in Table~\ref{tab:paradigms}.
Both versions of the evidence-free Self-Refine approach failed to yield any improvement ($| \Delta \text{F1} | \leq .03$ over baseline across all levels): in the VLM version, KerVL-3B and BTB3D ignored the feedback prompt while CT-CHAT and NV-Reason-CT approved all baseline reports.
For a fair evaluation, we fix the same TotalSegmentator triplets for all evidence-based methods. 
LLM Rewrite stayed within $\pm3$\% of the TotalSegmentator triplets (Table~\ref{tab:evidence}, first row) for all metrics except at the segment level (L4/L4n $-$25\%/$-$8\%), and achieved better results than Woodpecker and VEP.

\begin{table}[t]
\centering
\footnotesize
\caption{Refinement paradigms, micro F1, VLM average. 
}
\label{tab:paradigms}
\setlength{\tabcolsep}{2.2pt}
\begin{tabular}{@{}lcccccccc@{}}
\toprule
Paradigm & L1 & L2 & L2n & L3 & L3n & L4 & L4n & T$^\mathrm{H}$ \\
\midrule
\inputrows tables/table_3_v8_table_paradigms_abs_rows_noci.tex
Evidence prompting (VEP) & .57 & .67 & .50 & .21 & .15 & .06 & .05 & .32 \\
\bottomrule
\end{tabular}
\end{table}

\textbf{Evaluation of segmentation evidence.} 
We evaluate the segmentation-derived evidence triplets directly, assessing several segmenters and fusion policies (Table~\ref{tab:evidence}).
On L1, single-segmenter sources trade high recall (up to .82) for low precision (at most .55), highlighting a propensity to hallucinate nodules in clean scans.
The union of all triplets yields the highest L1 recall but the lowest precision, while MV achieves the best results among segmentation evidence, with the best L1 precision (.58) and F1 for L2n, L3, L3n, L4, L4n.
Across all evidence sources, purely-conditional metrics generally overstate the performance by more than .1 F1 points over negative metrics. 

\begin{table*}[htb]
\centering
\footnotesize
	\caption{Evaluation of segmentation evidence and fusion policies, scoring the triplets directly without report refinement; micro F1 [95\% CI]. First section: single-segmenter sources. Second section: Label-free consensus-based fusion. Third section: Fusion of VLM and segmentation evidence (average across VLM). Bold: best within each group; bold underlined: best overall.}
\label{tab:evidence}
\setlength{\tabcolsep}{2pt}
\begin{tabular}{lcccccccccc}
\toprule
Source & L1 P & L1 R & L1 F1 & L2 & L2n & L3 & L3n & L4 & L4n & T$^\mathrm{H}$ \\
\midrule
\inputrows tables/table_4_v10Test_table_evidence_a2perlevel_rows_nomax.tex
\bottomrule
\end{tabular}
\vspace{4pt}
\centering
\footnotesize
\caption{Report refinement with LLM Rewrite and Calibrated Gate: $\Delta$ micro F1 vs.\ baseline [95\% CI]. Lobe and segment gains for every generator, with presence preserved for the strongest. Shaded: CI excludes 0 (green: gain, red: loss).}
\label{tab:gate_delta}
\setlength{\tabcolsep}{2pt}
\resizebox{\textwidth}{!}{%
\begin{tabular}{lccccccccc}
\toprule
Generator & L1 & L2 & L2n & L3 & L3n & L4 & L4n & T & T$^\mathrm{H}$ \\
\midrule
\inputrows tables/table_5_v10Test_table_gate_delta_a2perlevel_rows.tex
\bottomrule
\end{tabular}}
\end{table*}

\textbf{Calibrated Gate.} 
We assess whether the segmentation models' loss in detection precision can be mitigated by leveraging VLM information and some annotated data (Table~\ref{tab:evidence}).
On presence, Calibrated Gate achieves the best overall precision and F1, albeit by a narrow margin (.66 vs. .65 conformal and .64 MV).
Compared to MV, Calibrated Gate achieves +.04 L2n, -.02 L3n, and ties L4n and T$^\mathrm{H}$.
The conformal edit strategy suffers from a large drop in performance at the segment level (L4/L4n .09/.09).
The gate's advantage depends on the calibration size: gradually increasing the number of labelled scans shows its performance reaches MV at roughly 50 samples (L1 F1 .64), but requires at least 400 samples to reach the full calibration's performance level.

\textbf{Report refinement: LLM Rewrite with Calibrated Gate evidence.}
We select Calibrated Gate as the best evidence source and LLM Rewrite the best-performing refinement method.
Table~\ref{tab:gate_delta} shows that, on average, all metrics except $T$ improved over the baseline.
In general, the refined reports reached the performance plateau set by the evidence triplets, averaging L3n F1 .33 (vs. evidence-only .34, see Table~\ref{tab:evidence}) and L4n F1 .17 (vs. .18).
Remarkably, on the best-performing NV-Reason-CT, our method preserves the baseline's highest L1 score, and adds +.23 L3n and +.17 L4n.

%

\section{Discussion}
\label{sec:discussion}

Lung nodule localisation should be evaluated at the report level to ensure clinical relevance.
Furthermore, evaluation should also include nodule-free reports to penalise hallucinated nodules. 
We therefore \textbf{publish a new benchmark and evaluation framework including novel \emph{negative} metrics}. 
Each metric has blind spots that the others cover: conditional metrics do not penalize hallucinations, negative metrics confound presence and localisation errors, and T$^\mathrm{H}$ fails to capture detailed anatomy since a GT \texttt{bilateral\_lungs} matches any predicted location.

Our analysis confirms VLMs' poor performance at generating reports with accurate and anatomically detailed lung nodule localisations, as observed in the literature~\cite{monon2026lost}.
\textbf{Even VLMs with high detection scores still report fine-grained localisations inaccurately.}
Refining CT reports based on segmentation-derived evidence substantially improved F1 at the lobe and segment levels, but \textbf{the evidence itself becomes the bottleneck} as nodule segmentation models are prone to false positives~\cite{setio2017validation}.
Consensus-based methods represent a first mitigation strategy: a simple MV evidence improves detection over the best-performing segmenter, but still falls short of the best VLM, calling for a method able to adaptively weigh both evidence sources.

Our proposed \textbf{Calibrated Gate has learned to trust strong VLMs' presence claims while falling back to segmenters for weaker VLM and finer anatomical detail}, promoting anatomically-specific localisations in reports. 
The gate therefore achieves an adaptive synthesis of the available state-of-the-art evidence, \textbf{improving localisation at inference time without requiring VLM modification}.
Furthermore, each injected claim can be easily traced back to the contingency tables determining its prior and likelihood, as well as to its segmented location in the image, \textbf{supporting explainability and auditability}.
Finally, our approach can be seen as a general protocol for fusing VLM and segmentation evidence claim by claim, and our triplet formulation enables extension to other pathological findings and relation types.

\section{Compliance with ethical standards}
\label{sec:ethics}
This research study was conducted retrospectively using open-access human subject data from the CT-RATE dataset, for which ethical approval was not required.

\section{Acknowledgments}
\label{sec:acknowledgments}
Experiments were carried out using Grid5000, one of the precursor infrastructures of the SLICES-FR testbed, operated by a scientific interest group including 14 major French academic institutes and Universities.

The authors used Claude (Anthropic) for writing code, debugging, and language editing. The authors take full responsibility and ownership for the contents of this paper.

\bibliographystyle{IEEEbib}
\bibliography{draft_v9}
\end{document}